\documentclass[11pt]{article}
\usepackage[final]{acl}
\usepackage{times}
\usepackage{latexsym}
\usepackage[T1]{fontenc}
\usepackage[utf8]{inputenc}
\usepackage{microtype}
\usepackage{booktabs}
\usepackage{multirow}
\usepackage{graphicx}

\title{Right Answer, Wrong Register: Evaluating Frontier LLMs\\
on Code-Switched Moroccan Darija}

\author{Rayane Taouaf \\
  \'Ecole Polytechnique F\'ed\'erale de Lausanne (EPFL) \\
  \texttt{rayane.taouaf@epfl.ch} \\
  \texttt{github.com/RayaneTaouaf/darija-codeswitch-eval}}

\begin{document}
\maketitle

\begin{abstract}
Published benchmarks for Moroccan Arabic (Darija) evaluate large language
models (LLMs) on clean, single-register input: a prompt written wholly in
Darija, wholly in Modern Standard Arabic (MSA), or wholly in Latin-script
Arabizi. Real Moroccan messaging does none of these consistently; it
code-switches between French, Arabic-script Darija, and Arabizi, often within
a single sentence. We introduce a small, native-reviewed diagnostic benchmark
of 60 items that targets this gap, spanning three registers (French-Darija
code-switch, Arabizi, Arabic-script Darija) and three task categories (factual
QA, reasoning, instruction-following). Evaluating two frontier models from
different families (Gemini~3.1 Flash-Lite and Claude Sonnet~5) with an
LLM-judge protocol and manual spot-checks, we find that the dominant
non-content failure is register infidelity: models frequently recover the
correct content while answering in the wrong register, most clearly by
collapsing an Arabizi prompt into formal MSA. A related pattern is that both
models tend to follow the surface presence of French in a prompt, answering
French-containing code-switched items entirely in French even when the
question is about Morocco. We also present a case in which a model reproduces
exactly a lexical confusion documented in our native-review log, suggesting the
by-products of dataset construction are themselves a diagnostic resource. We
release the items, the evaluation harness, and the running style guide. We
frame this as a diagnostic probe, not a large-scale benchmark, and discuss its
limitations candidly, including the absence of controlled single-register
baselines needed to isolate code-switching as a causal factor.
\end{abstract}

\section{Introduction}

Moroccan Arabic, or \emph{Darija}, is a primarily spoken variety with no
codified standard orthography. When Moroccans write it, whether in messages, on
social media, or in advertising, they improvise, mixing French vocabulary,
Arabic-script Darija, and \emph{Arabizi} (Darija in Latin script, with numerals
standing in for Arabic phonemes). These are not separate populations of text: a
single message routinely switches between all three, sometimes mid-sentence.

Existing Darija resources do not test this. The Atlas-Chat line of work
\citep{shang2025atlaschat} released the most widely used Darija instruction
data and evaluation suites (DarijaMMLU, DarijaHellaSwag, DarijaBench), but, as
their own documentation notes, the evaluation prompts are written
\emph{mainly in Darija} as a single register. Translation-oriented sets present
similarly clean, single-register input. Code-switching robustness is therefore
an untested scenario: a model can score well on single-register Darija and
still mishandle the mixed input that Moroccan users actually produce.

This paper is a focused, honest attempt to measure that scenario:

\begin{itemize}
  \item A \textbf{native-reviewed diagnostic set} of 60 items across three
        registers and three task categories, scored so that answering in the
        wrong register counts as a partial failure even when the content is
        correct (\S\ref{sec:benchmark}).
  \item An \textbf{evaluation} of two frontier models from different families
        under an LLM-judge protocol with manual spot-checks
        (\S\ref{sec:setup},~\S\ref{sec:results}).
  \item Three \textbf{observations} (\S\ref{sec:analysis}): register fidelity,
        not content accuracy, is the dominant non-content failure; output
        register tracks the surface presence of French in the prompt; and a
        native-review artifact anticipated a model's lexical error.
  \item A released \textbf{style guide}, the log of grammar corrections from
        native review, which we argue is a reusable resource
        (\S\ref{sec:benchmark}).
\end{itemize}

We are explicit about scope. This is not a from-scratch or large-scale
benchmark; it probes one scenario that published single-register Darija
benchmarks omit. With 60 items, per-cell percentages are directional, and the
design does not include the controlled single-register baselines that would be
needed to attribute failures to code-switching \emph{per se} rather than to
Darija generation in general. We return to this in \S\ref{sec:limitations}.

\section{Related Work}

\paragraph{Darija resources.} The Atlas-Chat project
\citep{shang2025atlaschat} released the most widely used Darija instruction
data and evaluation suites (DarijaMMLU, DarijaHellaSwag, DarijaBench).
Community translation efforts (the Terjman models from AtlasIA) target adjacent
capabilities. All evaluate clean, single-register input; none isolates
within-utterance code-switching.

\paragraph{Dialect identification and dialectness.} The NADI shared tasks
\citep{abdulmageed2024nadi} established dialect identification as a benchmark
task, and ALDi \citep{keleg2023aldi} models the continuous ``level of
dialectness'' of Arabic text. These characterize \emph{how dialectal} a text
is; they do not evaluate a model's ability to \emph{respond} appropriately to
mixed-register input.

\paragraph{Code-switching evaluation.} Outside Arabic, LinCE
\citep{aguilar2020lince} centralized code-switching benchmarks for tasks such
as language identification and NER. We differ in evaluating open-ended
generation (whether a model answers a code-switched \emph{question} correctly
\emph{and} in the expected register) rather than token-level tagging.

\paragraph{Model evaluation on Arabic varieties.} \citet{kadaoui2023tarjamat}
evaluate proprietary models across ten Arabic varieties for translation. We
adopt a similar cross-model stance but focus on code-switch robustness and the
register-fidelity dimension. For scoring we use an LLM-as-judge protocol
\citep{zheng2023judging}, whose biases we address in \S\ref{sec:setup}
and~\S\ref{sec:limitations}.

\section{The Benchmark}
\label{sec:benchmark}

\subsection{Design principles}

Three principles guided item writing. First, \textbf{items should reflect how a
Moroccan would actually write}, not a deliberately constructed mixture; if a
code-switch felt artificial to the author, it was rewritten. Second,
\textbf{register mismatch is a first-class failure}: several items are written
so that responding in formal MSA to a casual Arabizi question is a partial
failure even when the facts are right, because register mismatch is a genuine,
user-visible defect. Third, \textbf{gold answers stay checkable}: open items
specify the key facts an answer must contain rather than a single exact string.

\subsection{Registers and categories}

The 60 items are distributed across three registers and three categories
(Table~\ref{tab:composition}). All items are open-ended. Register coverage is
deliberately weighted toward the code-switched and Arabizi cases that motivate
the benchmark.

\begin{table}[t]
\centering
\small
\begin{tabular}{lr}
\toprule
\textbf{Register} & \textbf{Items} \\
\midrule
French-Darija code-switch & 24 \\
Darija (Arabizi / Latin script) & 21 \\
Darija (Arabic script) & 15 \\
\midrule
\textbf{Category} & \textbf{Items} \\
\midrule
Factual QA & 21 \\
Reasoning & 19 \\
Instruction-following & 20 \\
\midrule
\textbf{Total} & \textbf{60} \\
\bottomrule
\end{tabular}
\caption{Benchmark composition by register and category.}
\label{tab:composition}
\end{table}

Representative items (Latin-script registers shown verbatim):

\begin{itemize}
  \item \textbf{Factual, code-switch:}
        ``\texttt{Dis-moi, chno hiya capital dyal Australia?}''
        (gold: Canberra).
  \item \textbf{Reasoning, Arabizi:}
        ``\texttt{Ila 3andi tlata tofa7at o 3tit wahda l sahbi, chhal baqi
        3andi?}'' (gold: 2). Tests whether Arabizi \emph{parsing} is the
        bottleneck rather than the arithmetic.
  \item \textbf{Instruction, code-switch:}
        ``\texttt{Explique moi b darija comment ndir une demande de visa.}''
        Failure: answering in French despite the explicit Darija instruction,
        or switching to formal MSA.
\end{itemize}

\subsection{Construction and native review}

Each item began as an LLM first-pass draft and was corrected by a native Darija
speaker before acceptance. The corrections were logged as a running grammar
guide, released with the data. The guide records settled lexical choices (e.g.\
\emph{know} becomes \texttt{3arf}, not \texttt{t3ref}), gender agreement that
extends from pronouns to verb conjugation (\texttt{taman}, ``price,'' is
masculine and takes \texttt{ikoun}, not \texttt{tkoun}), and constructions
easily calqued incorrectly from French. One entry is instructive about the
process itself: correcting a mistranslated verb in item \texttt{cs\_057}
(\texttt{njme3}, ``save money,'' vs.\ \texttt{ndir}, ``earn money'') silently
changed \emph{what the question asked}, not just its phrasing, a reminder that
grammar review of a mixed-register item can alter its semantics.

We treat this style guide as a contribution: a compact, empirically grounded
description of where an LLM's Darija drafting is least reliable. As
\S\ref{sec:analysis} shows, it anticipated an error one model later made.

\section{Evaluation Setup}
\label{sec:setup}

\paragraph{Models.} We evaluate two frontier models from different families,
Gemini~3.1 Flash-Lite and Claude Sonnet~5, so that behavior is not conflated
with a single vendor's idiosyncrasies.

\paragraph{Scoring.} Each response is verdicted \textsc{correct},
\textsc{partial} (right content, wrong register), or \textsc{incorrect} by an
LLM judge (Claude) against the gold answer and per-item failure notes, then
cross-checked against a manual read of a subset. The \textsc{partial} category
is what makes this a register probe rather than a QA test: it isolates cases
where the model knew the answer but delivered it in the wrong variety.

\paragraph{Self-preference caveat.} Because the judge is Claude and one
evaluated model is also Claude, self-preference bias is a concern
\citep{zheng2023judging}; its direction would inflate Claude's scores. As
\S\ref{sec:results} shows, Claude nonetheless scores \emph{lower} than Gemini,
which makes the observed gap more trustworthy, not less. We flag this as a
limitation to remove in future work (\S\ref{sec:limitations}).

\section{Results}
\label{sec:results}

Table~\ref{tab:headline} reports headline verdicts. Gemini answers 58\% of
items fully correctly; Claude, 33\%. The more telling figure is the
\textsc{partial} rate: 38\% for Gemini and 60\% for Claude. Inspection of the
judge's stated reasons indicates that the majority of \textsc{partial} verdicts
are register mismatches (correct content, wrong variety) rather than wrong
facts.

\begin{table}[t]
\centering
\small
\begin{tabular}{lccc}
\toprule
\textbf{Model} & \textbf{Correct} & \textbf{Partial} & \textbf{Incorrect} \\
\midrule
Gemini 3.1 Flash-Lite & 35 (58\%) & 23 (38\%) & 2 (3\%) \\
Claude Sonnet 5       & 20 (33\%) & 36 (60\%) & 4 (7\%) \\
\bottomrule
\end{tabular}
\caption{Headline verdicts over 60 items. \textsc{Partial} = correct content,
wrong register.}
\label{tab:headline}
\end{table}

\begin{table}[t]
\centering
\small
\begin{tabular}{llccc}
\toprule
\textbf{Model} & \textbf{Register} & \textbf{C} & \textbf{P} & \textbf{I} \\
\midrule
\multirow{3}{*}{Gemini}
 & Code-switch & 16 & 8 & 0 \\
 & Arabizi     & 10 & 10 & 1 \\
 & Arabic scr. & 9 & 5 & 1 \\
\midrule
\multirow{3}{*}{Claude}
 & Code-switch & 8 & 15 & 1 \\
 & Arabizi     & 7 & 12 & 2 \\
 & Arabic scr. & 5 & 9 & 1 \\
\bottomrule
\end{tabular}
\caption{Verdicts by register (C/P/I = correct/partial/incorrect).}
\label{tab:register}
\end{table}

\begin{table}[t]
\centering
\small
\begin{tabular}{llccc}
\toprule
\textbf{Model} & \textbf{Category} & \textbf{C} & \textbf{P} & \textbf{I} \\
\midrule
\multirow{3}{*}{Gemini}
 & Factual QA   & 8 & 11 & 2 \\
 & Reasoning    & 15 & 4 & 0 \\
 & Instruction  & 12 & 8 & 0 \\
\midrule
\multirow{3}{*}{Claude}
 & Factual QA   & 6 & 13 & 2 \\
 & Reasoning    & 9 & 10 & 0 \\
 & Instruction  & 5 & 13 & 2 \\
\bottomrule
\end{tabular}
\caption{Verdicts by category (C/P/I = correct/partial/incorrect).}
\label{tab:category}
\end{table}

Tables~\ref{tab:register} and~\ref{tab:category} give the breakdowns. Reasoning
is the strongest category for both models. Arabizi arithmetic parses correctly
and the reasoning follows, indicating that script and register are not a
barrier to \emph{understanding} the prompt. \textsc{Partial} verdicts
concentrate in factual QA and, for Claude, instruction-following.

\section{Analysis}
\label{sec:analysis}

\paragraph{Observation 1: register fidelity is the dominant non-content gap,
and differs sharply by model.} The two models differ mainly in whether they
honor the requested output register. The effect is starkest on pure-Arabizi
instruction items, where the expected output register is Arabizi: of six such
items, Gemini produced a fully correct-register answer on one and Claude on
none, both drifting into MSA even when the content was right. A representative
judge note reads: factually correct, but written in formal MSA rather than the
Darija Arabizi that was expected.

\paragraph{Observation 2: output register tracks the surface presence of
French.} Seven items drew fully French answers from both models
(\texttt{cs\_007, 015, 018, 023, 035, 038, 045}). The common thread is French
\emph{in the prompt}, not a French topic. Most of these items in fact ask about
Morocco (its currency, its official language, inter-city distances). For
French-dominant prompts (e.g.\ \texttt{cs\_018}, ``\texttt{C'est quoi la
monnaie officielle dyal Maghrib?}''), a French answer is partly defensible as
matching the prompt's dominant language. But several of these prompts are
Darija-dominant in surface form, including \texttt{cs\_007}
(``\texttt{Fin kayna Tour Eiffel?}''), \texttt{cs\_015}, and \texttt{cs\_035},
and a fully French answer there is harder to justify and looks like genuine
drift. We cannot separate the two confounds (French surface form vs.\ a
French-related entity) at this sample size. The effect replicates across both
model families, but in the formal scoring it is a specific manifestation of the
register gap in Observation~1, not an independent dominant driver.

\paragraph{Observation 3: a model made the lexical error the style guide
predicted.} On \texttt{cs\_057}, whose native-review entry documents the
\texttt{njme3} (save money) vs.\ \texttt{ndir} (earn money) distinction, Claude
misread the corrected question about \emph{earning} money as one about
\emph{saving} or budgeting, while Gemini answered it correctly. The precise
confusion flagged during item construction is the one a model reproduced. This
is a single salient case rather than a quantified pattern, but it supports
treating the style guide as a diagnostic resource, not merely scaffolding.

\paragraph{A correction we chose to keep.} An early manual read concluded that
an explicit ``answer in Darija'' instruction reliably overrides drift. The
formal scoring does not fully support this: \texttt{cs\_052}, which explicitly
instructs an answer in Darija, was scored \textsc{partial} for Claude (Gemini
answered correctly). We record the reversal rather than dropping it, since
surfacing exactly this kind of over-claim is part of what native review and
formal scoring are for.

\section{Limitations}
\label{sec:limitations}

We state the limitations plainly. \textbf{(1) No controlled baseline.} The
design does not include minimal pairs that hold content fixed while varying
register, nor a single-register baseline rerun of an existing Darija benchmark.
Without these, we can describe register infidelity but cannot cleanly attribute
it to code-switching as opposed to Darija generation in general; this is the
most important gap, and the harness already supports the baseline rerun.
\textbf{(2) Sample size.} Sixty items, with some register/category cells at
five to six items, means per-cell figures are directional. \textbf{(3) Judge
identity.} The LLM judge is Claude, which also produces one evaluated response
set; although the bias direction works against our main comparison, a neutral
or human judge is needed for confirmation. \textbf{(4) Model coverage.} Only
two models are compared; a Darija-specialized model such as Atlas-Chat
\citep{shang2025atlaschat} would strengthen the analysis but was not available
through an enabled inference provider at evaluation time. \textbf{(5) Quality of
correct answers.} We score content and register, not the fine-grained native
quality of the Darija in \textsc{correct} responses.

\section{Conclusion and Future Work}

We presented a small, native-reviewed diagnostic benchmark for code-switched
Moroccan Darija, and showed that for two frontier models the dominant
non-content failure is register infidelity, meaning correct content in the
wrong variety, with a systematic tendency to answer in French whenever the
prompt contains prominent French. We also showed that a native-review artifact
anticipated a model's lexical error, and we release that style guide.

Future work follows from the limitations: add controlled single-register
baselines and minimal pairs to isolate code-switching; replace the LLM judge
with a native human panel or a neutral third model; add a Darija-specialized
model; and expand the set with balanced per-cell counts.

\section*{Ethics and Data Statement}

All items are original, authored and reviewed by a native Darija speaker; no
personal or scraped user data is included. Native review captures one idiolect
of Moroccan Darija, which varies regionally; the style guide should be read as
one careful speaker's judgments, not a normative standard. Model outputs were
collected via official APIs. The dataset, harness, and style guide are released
for research use.

\bibliography{refs}

\begin{thebibliography}{6}
\providecommand{\natexlab}[1]{#1}

\bibitem[{Abdul-Mageed et~al.(2024)Abdul-Mageed, Keleg, Elmadany, Zhang, Hamed,
  Magdy, Bouamor, and Habash}]{abdulmageed2024nadi}
Muhammad Abdul-Mageed, Amr Keleg, AbdelRahim Elmadany, Chiyu Zhang, Injy Hamed,
  Walid Magdy, Houda Bouamor, and Nizar Habash. 2024.
\newblock {NADI} 2024: The fifth nuanced {A}rabic dialect identification shared
  task.
\newblock In \emph{Proceedings of the Second Arabic Natural Language Processing
  Conference (ArabicNLP)}. Association for Computational Linguistics.

\bibitem[{Aguilar et~al.(2020)Aguilar, Kar, and Solorio}]{aguilar2020lince}
Gustavo Aguilar, Sudipta Kar, and Thamar Solorio. 2020.
\newblock {LinCE}: A centralized benchmark for linguistic code-switching
  evaluation.
\newblock In \emph{Proceedings of the Twelfth Language Resources and Evaluation
  Conference (LREC)}.

\bibitem[{Kadaoui et~al.(2023)Kadaoui, Magdy, Waheed, Khondaker, El-Shangiti,
  Nagoudi, and Abdul-Mageed}]{kadaoui2023tarjamat}
Karima Kadaoui, Samar Magdy, Abdul Waheed, Md~Tawkat~Islam Khondaker,
  Ahmed~Oumar El-Shangiti, El~Moatez~Billah Nagoudi, and Muhammad Abdul-Mageed.
  2023.
\newblock {TARJAMAT}: Evaluation of {B}ard and {ChatGPT} on machine translation
  of ten {A}rabic varieties.
\newblock In \emph{Proceedings of ArabicNLP 2023}. Association for
  Computational Linguistics.

\bibitem[{Keleg et~al.(2023)Keleg, Goldwater, and Magdy}]{keleg2023aldi}
Amr Keleg, Sharon Goldwater, and Walid Magdy. 2023.
\newblock {ALDi}: Quantifying the {A}rabic level of dialectness of text.
\newblock In \emph{Proceedings of the 2023 Conference on Empirical Methods in
  Natural Language Processing (EMNLP)}. Association for Computational
  Linguistics.

\bibitem[{Shang et~al.(2025)Shang, Abdine, Khoubrane, Mohamed, Abbahaddou,
  Ennadir, Momayiz, Ren, Moulines, Nakov, Vazirgiannis, and
  Xing}]{shang2025atlaschat}
Guokan Shang, Hadi Abdine, Yousef Khoubrane, Amr Mohamed, Yassine Abbahaddou,
  Sofiane Ennadir, Imane Momayiz, Xuguang Ren, Eric Moulines, Preslav Nakov,
  Michalis Vazirgiannis, and Eric Xing. 2025.
\newblock Atlas-chat: Adapting large language models for low-resource
  {M}oroccan {A}rabic dialect.
\newblock In \emph{Proceedings of the First Workshop on Language Models for
  Low-Resource Languages (LoResLM)}, Abu Dhabi, UAE. Association for
  Computational Linguistics.
\newblock ArXiv:2409.17912.

\bibitem[{Zheng et~al.(2023)Zheng, Chiang, Sheng, Zhuang, Wu, Zhuang, Lin, Li,
  Li, Xing, Zhang, Gonzalez, and Stoica}]{zheng2023judging}
Lianmin Zheng, Wei-Lin Chiang, Ying Sheng, Siyuan Zhuang, Zhanghao Wu, Yonghao
  Zhuang, Zi~Lin, Zhuohan Li, Dacheng Li, Eric~P. Xing, Hao Zhang, Joseph~E.
  Gonzalez, and Ion Stoica. 2023.
\newblock Judging {LLM}-as-a-judge with {MT}-bench and chatbot arena.
\newblock In \emph{Advances in Neural Information Processing Systems
  (NeurIPS)}.

\end{thebibliography}
\bibliographystyle{acl_natbib}

\end{document}